\documentclass[pdflatex,sn-nature,iicol]{sn-jnl}

\usepackage{graphicx}%
\usepackage{multirow}%
\usepackage{amsmath,amssymb,amsfonts}%
\usepackage{amsthm}%
\usepackage{mathrsfs}%
\usepackage[title]{appendix}%
\usepackage{xcolor}%
\usepackage{textcomp}%
\usepackage{manyfoot}%
\usepackage{booktabs}%
\usepackage{algorithm}%
\usepackage{algorithmicx}%
\usepackage{algpseudocode}%
\usepackage{listings}%
\theoremstyle{thmstyleone}%
\theoremstyle{thmstyletwo}%

\theoremstyle{thmstylethree}%

\begin{document}

\title[Article Title]{Differential Radiation Observations Enable Decoupling of Absorption and Scattering in Water}

\author[1]{\fnm{Yifeng} \sur{Zhou}}\email{2410114033@mails.szu.edu.cn}
\equalcont{These authors contributed equally to this work.}

\author[1,3,4]{\fnm{Huchuan} \sur{Ma}}\email{2250471005@email.szu.edu.cn}
\equalcont{These authors contributed equally to this work.}

\author[2,3,4]{\fnm{Qingquan}\sur{Li}}\email{Liqq@email.szu.edu.cn} 

\author[5]{\fnm{Junyi}\sur{Zhang}}\email{zhangjunyi@szpu.edu.cn} 

\author*[1,3,4]{\fnm{Dejin} \sur{Zhang}}\email{djzhang@szu.edu.cn}

\affil[1]{\orgdiv{School of Architecture \& Urban Planning}, \orgname{Shenzhen University},  \city{Shenzhen}, \postcode{518060}, \country{China}}

\affil[2]{\orgdiv{College of Civil and Transportation Engineering}, \orgname{Shenzhen University},  \city{Shenzhen}, \postcode{518060}, \country{China}}

\affil[3]{\orgdiv{Guangdong Key Laboratory of Urban Informatics}, \orgname{Shenzhen University},  \city{Shenzhen}, \postcode{518060}, \country{China}}

\affil[4]{\orgdiv{Key Laboratory for Geo-Environmental Monitoring of Great Bay Area}, \orgname{MNR},  \city{Shenzhen}, \postcode{518060}, \country{China}}

\affil[5]{\orgdiv{School of Integrated Circuits}, \orgname{Shenzhen Polytechnic University},  \city{Shenzhen}, \postcode{518055}, \country{China}}

\abstract{Absorption and scattering parameters characterize underwater light propagation, but coupled optical effects make parameter estimates nonunique and unstable. Radiant energy attenuation and accumulation of scattered light along the imaging path arise from distinct mechanisms and respond differently across propagation scales, providing a physical basis for distinguishing their contributions. Therefore, we propose a synchronous observation method based on multi-camera reference differencing. By establishing incremental degradation relationships and luminance residual constraints at different imaging distances, with utilizing the different responses to distance, improves the identifiability of coupled parameters. Simulation experiments and controlled tank experiments validated the method’s effectiveness. In natural waters, restoration reduced color difference from 26.93 to 9.17 and error of 3D reconstruction decreased from 3.48 to 1.56 cm. The results show that complementary constraints based on distinct radiative transfer responses improve water optical parameter identifiability and provide a new observational strategy for quantitative optical sensing in complex underwater environments.}

\maketitle

\section*{Introduction}
Underwater optical imaging captures target appearance, texture, and spectral features at high spatial resolution, supporting underwater observation and quantitative measurement\cite{1,2,3,4}. However, absorption and scattering by water attenuate target radiance, reduce contrast, and distort color\cite{59,6}. The resulting signal deviates from the target’s intrinsic signature, limiting the accuracy of localization, precision measurement, and spectral identification. The central challenge in quantitative underwater optical sensing is thus to accurately characterize water’s effects on radiative transfer and faithfully recover target characteristics from degraded observations for reliable measurement\cite{7}.

Underwater radiative transfer models explain image degradation and provide a basis for estimating water optical properties by inversion. Two forms of coupling limit inversion reliability. External coupling arises because the observed signal depends jointly on water optical properties, target radiance, illumination, and imaging geometry\cite{56,8}. Uncertainties in target radiance, illumination, and geometry can therefore propagate into parameter estimates. Internal coupling arises when different combinations of absorption and scattering coefficients produce similar radiometric responses\cite{57}. Together, these effects obscure the medium’s contribution to the observed signal. Even an accurate imaging  model cannot guarantee unique, stable estimates. Improving parameter identifiability therefore requires observational constraints that reduce external influences and distinguish the contributions of absorption and scattering.

Existing methods for estimating coupled water optical parameters use single-frame priors or exploit relationships between successive frames to reduce uncertainty\cite{11,52,53,49,50,12,13}. Single-frame methods constrain the solution space using priors on scene features or parameter relationships. If these priors do not hold, estimates may be biased. Multi-frame methods exploit changes in viewing geometry and imaging distance to constrain inversion. However, if responses to absorption and scattering remain highly correlated across frames, additional observations do little to alleviate internal coupling or improve identifiability. Temporal changes in target state or water conditions can further increase uncertainty and reduce consistency across frame\cite{14,15,55}. Decoupling these parameters requires identifying how absorption and scattering produce distinct radiometric responses and translating those differences into observational constraints, while limiting uncertainty from external factors and reducing reliance on additional observations and external priors.

\begin{figure*}[t]
    \centering
    \includegraphics[width=\textwidth]{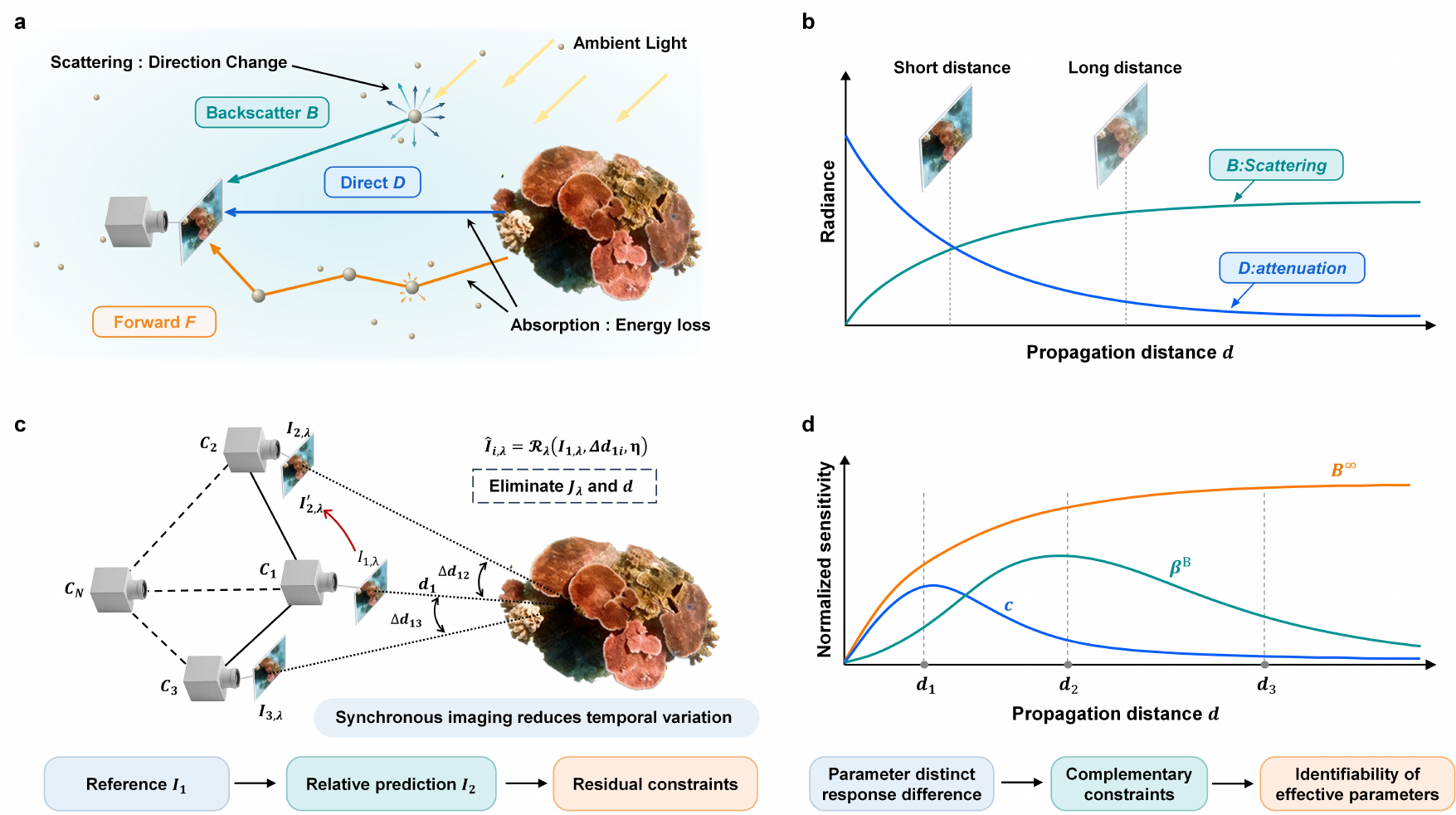}
    \caption{\textbf{Physical basis of synchronized multi-camera differential imaging for estimating water optical parameters}.\textbf{a} Underwater image formation. Absorption dissipates radiant energy, while scattering redirects light. The camera receives directly transmitted target light \(D\), forward-scattered target light \(F\), and backscattered ambient light \(B\).\textbf{b} Distance-dependent radiance. As propagation distance increases, direct target radiance decreases and backscattered radiance approaches a limiting value. \textbf{c} Synchronized cameras observe the same target at known differences in imaging distance. The reference image predicts the radiance at the other cameras, yielding residual constraints. \textbf{d} Normalized radiometric sensitivities to the attenuation coefficient \(c\), effective backscatter accumulation rate \(\beta^{B}\), and asymptotic backscattered radiance \(B^\infty\). Sampling distances with distinct sensitivity profiles provides complementary constraints for identifying these parameters.}
    \label{F1}
\end{figure*}

Our earlier theoretical and experimental work showed that absorption and scattering jointly impact underwater radiative transfer but produce distinct distance-dependent radiometric responses. Absorption continuously dissipates radiant energy. Because the energy available for absorption decreases along the path, the absolute radiance loss per unit distance is greater at shorter distances\cite{16}. Scattering redistributes the direction of radiation, deflecting some target light from its original path and coupling ambient radiation into the sensor's reception\cite{58,11}. As the effective path length increases, backscattered radiance accumulates and accounts for a larger fraction of the observed radiance. Therefore, absorption and scattering not only have essential differences in the mechanism of radiation energy action, but also exhibit differential characteristics in spatial accumulation mode, effective action scale, and radiation contribution in different distance intervals. The characterization of radiation variations at different imaging distances creates conditions for the identification and decoupling of two physical effects.

Building on these findings, we  proposed an observation method based on multi-camera reference differencing(Fig.~\ref{F1}c). The cameras simultaneously observe the same target at known differences in imaging distance, reducing the influence of temporal variation on  target and environmental conditions. By leveraging the mechanisms and response differences between absorption and scattering, we explore the selective characterization capabilities of different imaging distances for these two physical processes and establish a physically constrained multi-distance observation relationship. At shorter distances, most of direct target radiance reaches the sensor, helping characterize attenuation. At longer distances, the backscatter provides complementary information on how scattering redistributes radiant energy. Together, these observations improve parameter identifiability.Further, establishing radiometric differential model relative to the reference camera to suppress the influence of target radiance and other non-water factors, highlighting the radiometric response to the medium’s optical properties and differences in path length. Using physical priors on the wavelength dependence of absorption and the non negativity of optical parameters to restrict the inversion to physically feasible solutions and improve the stability and physical reliability of the estimates\cite{12,14}.

We evaluated the distance-dependent responses, the physical validity of the estimates, and their practical utility through simulations, tank experiments, and natural-water experiments. In simulations, the optimal imaging distance difference varied by parameter, suggesting that energy dissipation and backscatter accumulation occur on distinct spatial scales. With the same number of observations, inversion accuracy reached approximately 98\% using multiple distance differences, compared with approximately 94\% for each of configurations using a single difference. This gain supports the use of complementary distance constraints to improve identifiability. In controlled tank experiments, the estimated attenuation coefficient followed the trend of the reference absorbance. At all wavelengths, the calibration fits yielded $R^2>0.90$. These results support the physical relationship between the inverted parameters and the optical behavior of the medium. In natural waters, parameter-based restoration reduced mean color difference {\unboldmath$\Delta E_{00}$} from 26.93 to 9.17 and 3D reconstruction RMSE from 3.48 cm to 1.56 cm, demonstrating improved recovery of both target radiance and structure\cite{31,35,36}.

\section*{Results}\label{sec2}
\subsection*{Analysis of parameter identifiability}
The underwater imaging signal comprises directly transmitted target light, forward-scattered light, and backscattered light, as shown in (Fig.~\ref{F1}a). The classical Jaffe–McGlamery model expresses the radiance measured in band \(\lambda\) at propagation distance $d$ as\cite{1,16,17}:

\begin{equation}
{I}_{\lambda}\left(x,y,d\right)={D}_{\lambda}\left(x,y,d\right)+{F}_{\lambda}\left(x,y,d\right)+{B}_{\lambda}\left(d\right)
\tag{1}
\label{eq1}
\end{equation}

The attenuated direct component is \(D_{\lambda}=J_{\lambda}(x,y)\exp(-c_{\lambda}d)\), where \(J_{\lambda}\) denotes intrinsic target radiance and \(I_{\lambda}\) measured brightness. The total attenuation coefficient is \(c_{\lambda}=\alpha_{\lambda}+\beta_{\lambda}\), where \(\alpha_{\lambda}\) and \(\beta_{\lambda}\) denote the absorption and scattering coefficients, respectively. The original model describes forward scatter \(F_{\lambda}\) with a spatial convolution kernel. The effective path-radiance model expresses backscatter as:

\begin{equation}
B_{\lambda}(d)=B_{\lambda}^{\infty}\left[1-\exp\!\left(-\beta_{\lambda}^{B}d\right)\right]
\tag{2}
\label{eq2}
\end{equation}
Here, \(B_{\lambda}^{\infty}\) denotes background light intensity at infinite range, and \(\beta_{\lambda}^{B}\) characterizes the effective rate of backscatter accumulation along the path.

Absorption converts radiant energy into other forms, including the medium’s internal energy. Scattering redirects some target light away from the camera and ambient light into sensor\cite{13,16,57}. Both processes attenuate direct target radiance, while backscattered radiance accumulates along the viewing path(Fig.~\ref{F1}a). At shorter imaging distances, most of direct radiation typically reaches the sensor. As the path lengthens, backscattered radiation gradually accounts for a larger share of the total(Fig.~\ref{F1}b). This shift reflects the attenuation of direct radiation and the accumulation of backscattered radiation along the path.

These mechanistic differences aid in identification only if the parameters produce distinguishable responses. Let \(\theta_{\lambda}=[c_{\lambda},G_{\lambda},B_{\lambda}^{\infty},\beta_{\lambda}^{B}]^{\mathsf{T}}\) denote the effective parameter vector, with \(G_{\lambda}\) representing effective forward scattering. The observation model for path \(i\) is \(I_{i,\lambda}=\mathcal{T}(J_{\lambda},d_i,\theta_{\lambda})\). Internal coupling occurs when distinct parameter sets produce nearly identical observations, as in Eq.\eqref{eq3}:

\begin{equation}
\mathcal{T}[J_{\lambda},d_i,\theta_{\lambda,1}]\approx\mathcal{T}[J_{\lambda},d_i,\theta_{\lambda,2}],\qquad \theta_{\lambda,1}\ne\theta_{\lambda,2}
\tag{3}
\label{eq3}
\end{equation}

To quantify how parameter sensitivity varies with distance, we construct the Jacobian \(J=\frac{\partial I_{i,\lambda}}{\partial\theta_{\lambda}}\) of the measured response. With other conditions fixed, the direct and backscattered components yield:

\begin{equation}
\begin{aligned}
\frac{\partial D_{\lambda}}{\partial c_{\lambda}}
  &= -J_{\lambda} d \exp(-c_{\lambda} d), \\
\frac{\partial B_{\lambda}}{\partial \beta_{\lambda}^{B}}
  &= B_{\lambda}^{\infty} d \exp(-\beta_{\lambda}^{B} d).
\end{aligned}
\tag{4}
\label{eq4}
\end{equation}

Differentiating these sensitivities with respect to distance gives the mixed second derivatives of the radiometric response(Fig.~\ref{F1}d). Eq.\eqref{eq5} gives the characteristic distances of maximum absolute sensitivity for each parameter

\begin{equation}
\Delta d_{c_{\lambda}}=\frac{1}{c_{\lambda}},\qquad
\Delta d_{\beta_{B,\lambda}}=\frac{1}{\beta_{B,\lambda}},\qquad
\Delta d_{B_{\lambda}^{\infty}}\to\infty
\tag{5}
\label{eq5}
\end{equation}

Distinct response scales make the information available about each parameter distance dependent. High sensitivity to one parameter alone does not ensure joint identifiability. For candidate distances \(\mathcal{P}=\{d_1,\ldots,d_M\}\), let \(\mathbf{s}_p(\mathcal{P})\) collect the sensitivities to component \(p\) of \(\theta_{\lambda}\) across distances. For equally weighted observations, the response correlation is

\begin{equation}
\rho_{pq}(\mathcal{P})=
\frac{\left|\mathbf{s}_p^{\mathsf{T}}\mathbf{s}_q\right|}
{\left\lVert\mathbf{s}_p\right\rVert_2\,\left\lVert\mathbf{s}_q\right\rVert_2}
\tag{6}
\label{eq6}
\end{equation}

As \(\rho_{pq}\) approaches 1, the response vectors become nearly collinear, so additional observations at similar distances do little to improve identifiability. Choosing where different parameters respond most strongly may reduce correlation and provide complementary constraints. In this model, \(\alpha_{\lambda}\) and \(\beta_{\lambda}\) enter the propagation terms only through total attenuation \(c_{\lambda}=\alpha_{\lambda}+\beta_{\lambda}\) and thus have identical direct sensitivities. Multiple distances help distinguish effective contributions such as total attenuation, forward scatter, and backscatter. Separately estimating absorption and scattering coefficients still requires additional spectral or physical relationships.

Observations at multiple imaging distances mitigate internal coupling, but measured radiance still depends on both water optical parameters \(\theta\) and external parameters such as intrinsic target radiance \(J\) and absolute imaging distance \(d\). This external coupling propagates uncertainty in \(\eta=(J_\lambda,d)\) into estimates of \(\theta\). The inversion must therefore eliminate its dependence on \(J\) and \(d\).

Conventional single-frame methods use priors to separate unknowns\cite{3,18}. Priors that poorly represent the scene can bias estimates and obscure distinctions between coupled parameters. Multi-frame methods observe the same target point at successive imaging distances and directly invert the radiance differences in Eq.\eqref{eq7}:

\begin{equation}
\begin{aligned}
\Delta I_{ij,\lambda}
  &= I_{i,\lambda} - I_{j,\lambda} \\
  &= \mathcal{T}[J_{\lambda}(x,y), d_i, \theta_{\lambda}]
   - \mathcal{T}[J_{\lambda}(x,y), d_j, \theta_{\lambda}]
\end{aligned}
\tag{7}
\label{eq7}
\end{equation}

\begin{figure*}[t]
    \centering
    \includegraphics[width=\textwidth]{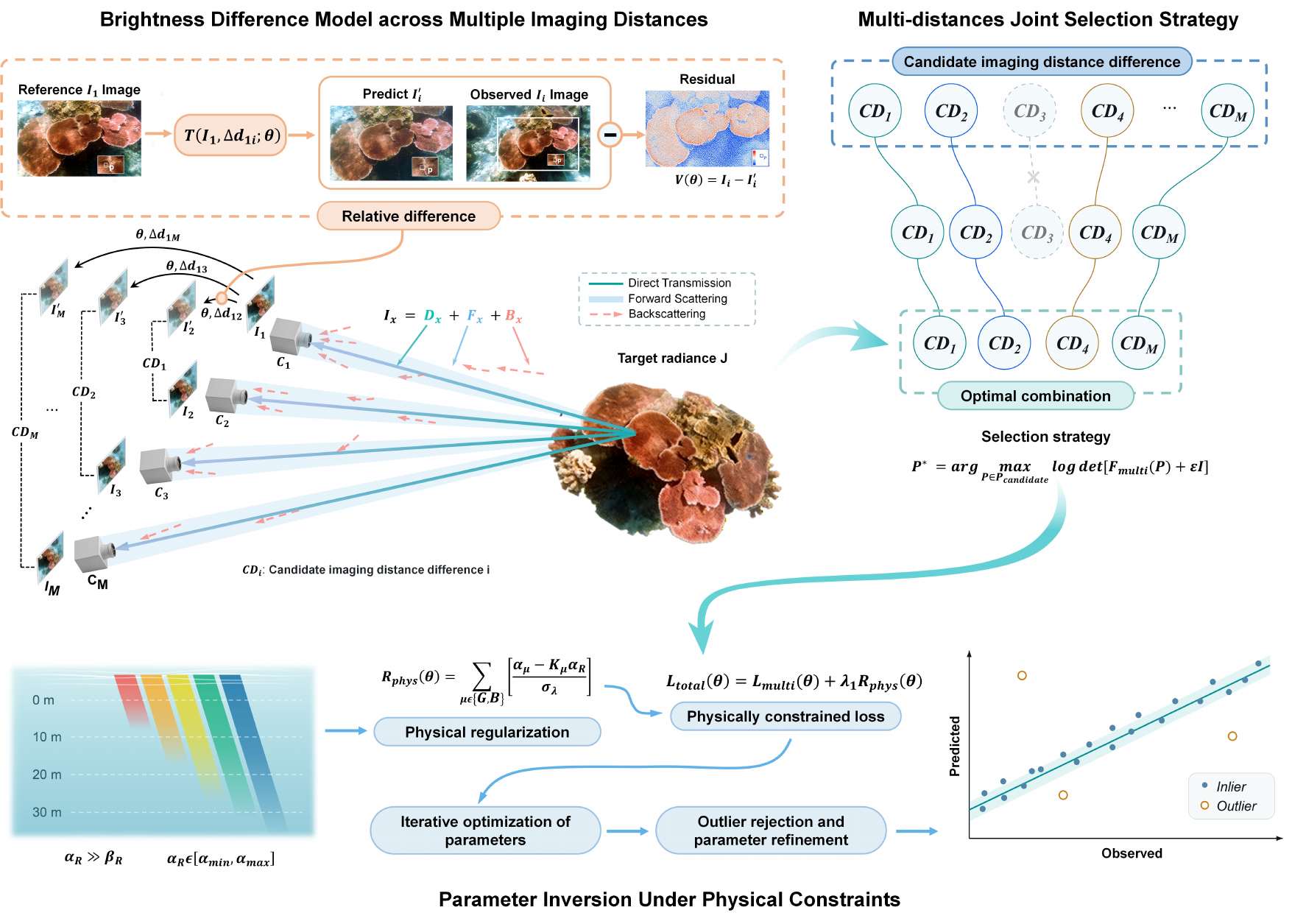}
    \caption{\textbf{Framework for proposed method for measuring water optical parameters based on multi-camera differential observation}. The framework comprises three components: brightness difference model across multiple imaging distances, multi-distances joint selection strategy, and parameter inversion under physical constraints.}
    \label{F2}
\end{figure*}

Direct differencing reduces the degrees of freedom because the observations share intrinsic target radiance \(J_\lambda(x,y)\). However, absolute imaging distance \(d\) still requires estimation. Changes in target state, illumination, or water conditions between frames can also affect radiance differences, obscuring the effect of imaging distance. 

\subsection*{Distinct distance responses guide parameter decoupling}
We use the distance dependence identified above to design complementary observations of the same target. Multiple cameras simultaneously observe the same target to capture complementary physical responses under consistent observational conditions. Geometric calibration determines the imaging distance difference \(\Delta d_{1i}=d_i-d_1\) between camera \(i\) and reference camera 1. The cameras thus measure radiation over different imaging distance, with the reference observation serving as the common base for constructing relative propagation predictions and differential residuals:

\begin{equation}
\begin{aligned}
\widehat{I}_{i,\lambda}
&=\mathcal{R}_{\lambda}(I_{1,\lambda},\Delta d_{1i};\eta)\\
  &= I_{1,\lambda} e^{-(\alpha_\lambda+\beta_\lambda)\Delta d_{1i}}
   + I_{1,\lambda} e^{-(\alpha_\lambda+\beta_\lambda)\Delta d_{1i}} \\
  &\quad {}\ast
    \bigl(e^{-G_\lambda\Delta d}
       - e^{-(\alpha_\lambda+\beta_\lambda)\Delta d_{1i}}\bigr)
    F^{-1}\!\left\{e^{-Kf\Delta d_{1i}}\right\} \\
  &\quad {}+ B^{\infty,\lambda}
    \bigl(1-e^{\beta_{B,\lambda}\Delta d_{1i}}\bigr).
\end{aligned}
\tag{8}
\label{eq8}
\end{equation}
The reference measurement replaces an explicit description of intrinsic target radiance and absolute imaging distance. Modeling only the additional degradation over the known distance difference eliminates explicit estimation of \(J\) and \(d\), leaving the water optical parameters \(\theta\) as the unknowns.

The predicted and measured intensities of the non-reference image define the brightness residuals for a single difference in imaging distance:
\begin{equation}
\qquad
V_{i,\lambda}=I_{i,\lambda}-\widehat{I}_{i,\lambda}
\tag{9}
\label{eq9}
\end{equation}

We select imaging distance differences that span ranges of high sensitivity and jointly distinguish parameter responses. For each candidate set \(\mathcal{P}\), we construct the Jacobian \(J_{\mathcal{P}}=\partial V_{\mathcal{P}}/\partial\theta\) from all differential residuals and form the weighted information matrix \(\mathcal{Q}_{\theta}=J_{\mathcal{P}}^{\mathsf T}WJ_{\mathcal{P}}\). The optimal set \(\mathcal{P}^{*}\) maximizes its regularized log-determinant, as given in Eq.\eqref{eq9}:

\begin{equation}
   \qquad
\mathcal{P}^{*}
=\underset{\mathcal{P}\in\mathcal{P}_{\mathrm{candidate}}}
{\operatorname{arg\,max}}\,
\log\det\!\left[\mathcal{Q}_{\theta}(\mathcal{P})+\varepsilon I\right]
\tag{10}
\label{eq10}
\end{equation}
Here, \(W\) is the observation weight matrix and \(\varepsilon\) the numerical regularization coefficient. The information matrix captures sensitivity magnitudes and response independence, favoring distance differences that provide strong, complementary constraints across parameters. Regularization improves numerical stability but cannot resolve structural non-identifiability. For the selected configuration, we combine differential residuals across spectral bands and nonreference cameras to define the inversion objective:

\begin{equation}
L(\theta)
=\sum_{n\in\mathcal{P}^{*}}
\sum_{\lambda\in\{R,G,B\}}
\left\lVert\mathbf{V}_{n,\lambda}(\theta)\right\rVert_{2}^{2}
\tag{11}
\label{eq11}
\end{equation}

The multi-distance brightness-difference loss relies primarily on image observations and may admit physically implausible local minima in complex waters. Underwater propagation physics can provide priors independent of observation residuals that narrow the feasible solution space and mitigate parameter coupling and non uniqueness\cite{19,20}. We therefore jointly optimize the parameters subject to wavelength-dependent absorption and non negativity constraints.

Within a given water body, the wavelength dependence of absorption provides a prior for cross-channel parameter estimation\cite{21}. Calibration data relate the blue- and green-channel absorption coefficients to the red-channel reference \(\alpha_R\) as follows:

\begin{equation}
{R}_{phys}\left(\theta\right)=\sum_{c\in \left\{G,B\right\}}^{}{\left(\frac{{\alpha}_{c}-{K}_{c}{\alpha}_{R}}{{\sigma}_{c}}\right)}^{2}
\tag{12}
\label{eq12}
\end{equation}
where ${K}_{c}$ is a proportionality coefficient determined from the water type or calibration data, and ${\sigma}_{c}$ represents the allowable spectral deviation. Adding the regularization term to the original loss yields the total objective function:

\begin{equation}
{L}_{total}\left(\theta\right)=L\left(\theta\right)+{\lambda}_{1}{R}_{phys}\left(\theta\right)
\tag{13}
\label{eq13}
\end{equation}
where $L(\theta)$ measures the discrepancy between model predictions and observations, and $ {\lambda}_{1}$ controls the weight of the prior constraint.

Starting from the energy mechanisms underlying absorption and scattering, through the distance-dependent responses of direct and backscattered radiation to relate parameter sensitivity to response distinguishability. Synchronized observations at different distances provide differences and complementary information, which jointly constrain the inversion and improve water optical parameter distinguishability. On this basis, we develop an inversion framework combining multi-camera differential observations with physical prior constraints.

\subsection*{Overview}
The framework of the proposed method for measuring water optical parameters based on multi-camera differential observation is illustrated in Fig.\ref{F2}. (1) Formulate  brightness difference model across multiple imaging distances. Multiple cameras synchronously observe the same target with known differences in imaging distance. Theoretical non-reference brightness is predicted from the reference brightness to characterize the degradation caused by the additional imaging distance, and a brightness residual loss function is constructed. (2) Design a joint estimation strategy for multiple imaging distances. Parameter sensitivities are analyzed using the Jacobian matrix to identify high-sensitivity ranges, guiding the selection of differences in imaging distance and joint optimization. (3) Develop parameter estimation method constrained by physical laws. The wavelength dependence of absorption and scattering in the visible spectrum, together with parameter non-negativity, is incorporated as regularization constraints to narrow the solution space and suppress solutions inconsistent with the physics of light propagation.

\subsection*{Experimental design}
To assess the accuracy of parameter inversion in differential observations at multiple imaging distances, the ability of the inverted parameters to characterize water body degradation, and the support for image reconstruction, this paper designed three types of experiments: simulation, cross-validation using a controlled water tank, and real-world scene reconstruction with downstream task evaluation.  We conducted simulations, controlled tank cross-validation, and real-world scene reconstruction with downstream task evaluation to assess inversion accuracy from differential observations at multiple imaging distances and to determine whether the estimates characterize water-induced image degradation and support image reconstruction.

\begin{figure*}[htbp]
\centering
\includegraphics[width=\textwidth,keepaspectratio]{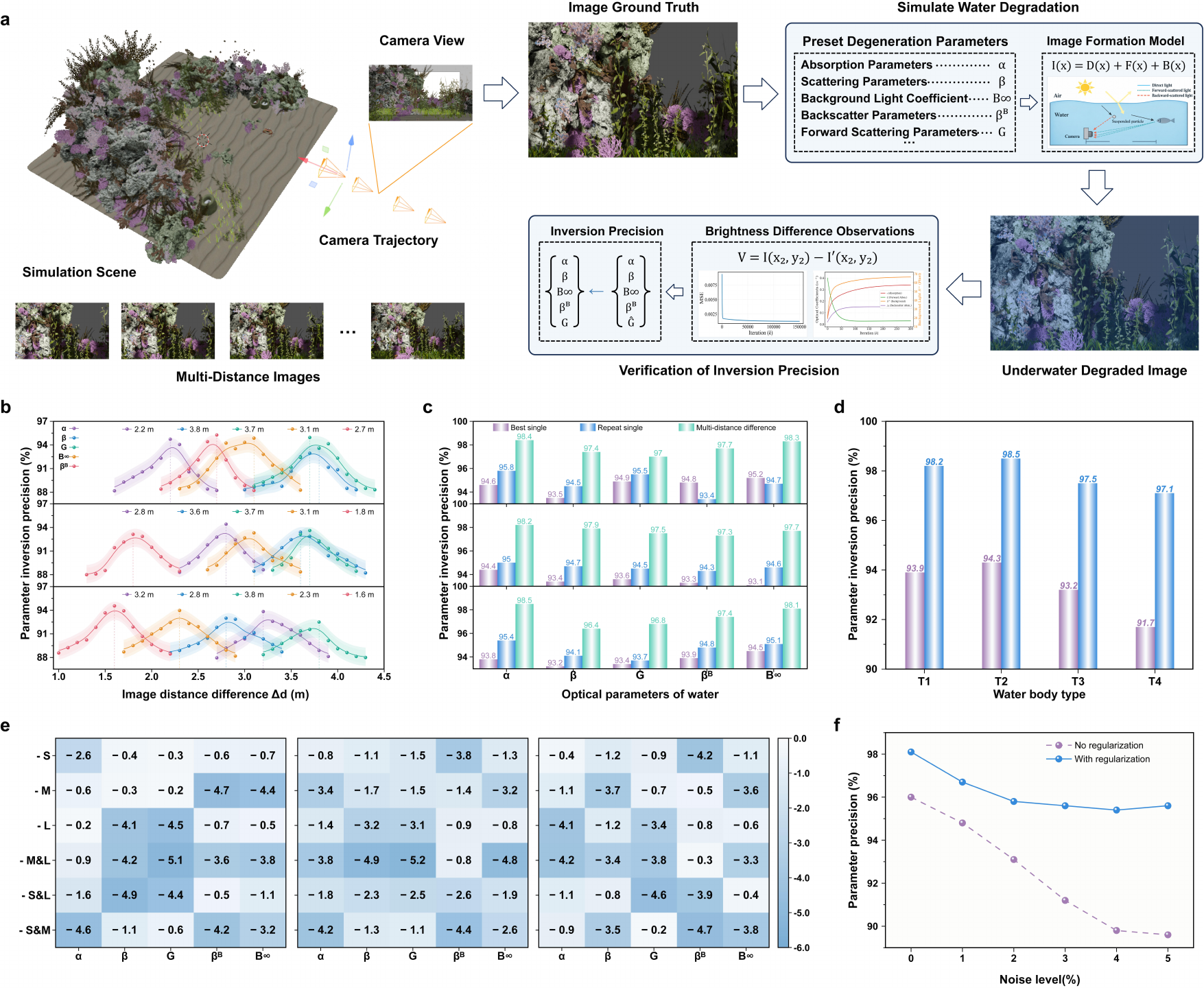}
\caption{\textbf{Simulation results for parameter estimation.} \textbf{a} Workflow for underwater image generation and parameter estimation and acquisition of degraded image sequences of the same scene at multiple imaging distances using the camera trajectory and known poses. \textbf{b} Estimation accuracy as a function of difference in imaging distance $\Delta d$ for different parameters in the red, green and blue channels of Type 1 water. Vertical dashed lines indicate the optimal differences in imaging distance. \textbf{c} Ablation results comparing the optimal single difference in imaging distance, repeated single difference in imaging distance and full set of multiple differences in imaging distance across the RGB channels, with equal numbers of observations. \textbf{d} Overall accuracy gains achieved using multiple differences in imaging distance across four water types.\textbf{e} Ablation results obtained by dividing differences in imaging distance into short, medium and long ranges (S, M and L) and removing different combinations of these ranges. \textbf{f} Estimation accuracy as a function of noise level with and without regularization.}
\label{F3}
\end{figure*}

A simulation environment with known ground-truth parameters and controllable imaging distances and noise was constructed. Different observation schemes with differences in imaging distance and regularization ablations were used to evaluate the accuracy and stability of joint inversion. The inverted parameters were then used for image restoration and compared with ULAP\cite{22}, CBLA\cite{23}, Fusion\cite{24}, LANet\cite{25}, PUIE\cite{26}, CLUIE\cite{27}, HUPE\cite{28}, SSUIE\cite{29}, and CLIP-UIE\cite{30}. Restoration was evaluated using color difference $\Delta E_{00}$\cite{31} and structural similarity\cite{32} (SSIM), with undegraded images as references. These experiments examine whether accurate parameter inversion supports the recovery of target colors and structures under ideal conditions and assess the advantages of parameter-driven restoration over the comparison methods.

Cross-validation experiment in controlled tank. Water conditions were varied to produce changes in attenuation and scattering. The estimated attenuation parameters and total backscatter were compared with independently measured reference absorbance and suspended solids concentration, respectively. Trends, wavelength-dependent responses, and correlations were examined to assess whether the estimates capture changes in water conditions. Physically consistent responses and agreement with independent measurements would support their validity as indicators of water-induced image degradation.

Evaluation of parameter-driven image restoration and downstream task performance. Real scenes were established with reference images and three-dimensional models. Restored images using the estimated parameters and assessed color and structural fidelity using the same comparison methods and metrics as in the simulations. We evaluated feature matching and 3D reconstruction to test whether restoration improves cross-view correspondence and geometric accuracy. These evaluations would demonstrate the utility of the inverted parameters for recovering target appearance and supporting visual measurement in natural waters.

\subsection*{Simulation experiments for parameter inversion}
\begin{table*}[h]
\centering
\refstepcounter{table}
\label{T1}
\textbf{Tab.~\thetable\ Evaluation of quantitative indicators for the restoration of simulated experimental images}\par\medskip
\scriptsize\bfseries
\renewcommand{\arraystretch}{1.3}
\resizebox{\textwidth}{!}{%
\begin{tabular}{l*{10}{c}}
\toprule
& \multicolumn{2}{c}{Type 1} & \multicolumn{2}{c}{Type 2} & \multicolumn{2}{c}{Type 3} & \multicolumn{2}{c}{Type 4} & \multicolumn{2}{c}{Average} \\
\cmidrule(lr){2-3}\cmidrule(lr){4-5}\cmidrule(lr){6-7}\cmidrule(lr){8-9}\cmidrule(lr){10-11}
Method & $\Delta E_{00}\downarrow$ & $\mathrm{SSIM}\uparrow$ & $\Delta E_{00}\downarrow$ & $\mathrm{SSIM}\uparrow$ & $\Delta E_{00}\downarrow$ & $\mathrm{SSIM}\uparrow$ & $\Delta E_{00}\downarrow$ & $\mathrm{SSIM}\uparrow$ & $\Delta E_{00}\downarrow$ & $\mathrm{SSIM}\uparrow$ \\
\midrule
ULAP\cite{22} & 17.58 & 0.728 & 15.84 & 0.797 & 19.90 & 0.425 & 16.84 & 0.687 & 17.54 & 0.659 \\
CBLA\cite{23} & 10.13 & 0.806 & 9.46 & 0.822 & 10.71 & 0.817 & 16.67 & 0.791 & 11.74 & 0.809 \\
Fusion\cite{24} & 6.89 & 0.849 & 6.48 & 0.845 & 7.36 & 0.836 & 16.17 & 0.763 & 9.22 & 0.823 \\
LANet\cite{25} & 11.13 & 0.783 & 11.43 & 0.816 & 14.60 & 0.875 & 14.89 & 0.753 & 13.01 & 0.807 \\
PUIE\cite{26} & 11.29 & 0.819 & 9.98 & 0.815 & 12.73 & 0.807 & 14.94 & 0.730 & 12.24 & 0.793 \\
CLUIE\cite{27} & 8.86 & 0.872 & 8.81 & 0.839 & 11.98 & 0.769 & 13.11 & 0.783 & 10.69 & 0.815 \\
HUPE\cite{28} & 10.09 & 0.859 & 9.16 & 0.837 & 12.70 & 0.796 & 14.16 & 0.786 & 11.53 & 0.819 \\
SSUIE\cite{29} & 9.77 & 0.873 & 9.58 & 0.857 & 14.82 & 0.811 & 14.38 & 0.766 & 12.13 & 0.827 \\
CLIP-UIE\cite{30} & 8.04 & 0.880 & 8.82 & 0.878 & 11.75 & 0.856 & 16.33 & 0.802 & 11.24 & 0.854 \\
\midrule
Ours & 4.17 & 0.928 & 4.26 & 0.907 & 4.41 & 0.912 & 4.73 & 0.891 & 4.39 & 0.909 \\
\bottomrule
\end{tabular}}
\end{table*}

We simulated four water types with known ground-truth parameters and controllable imaging distances and noise (Fig.~\ref{F3}a): typal Type 1, Type 2 with balanced absorption and scattering, absorption-dominated Type 3, and scattering-dominated Type 4. Supplementary Table 1 lists the parameter settings. We identified the optimal imaging distance difference for each parameter and tested joint inversion accuracy and stability through ablations of distance differences and regularization. We compared with other restoration methods using color difference and structural similarity to assess the fidelity and benefits of parameter-driven restoration under ideal conditions.

For Type 1, inversion accuracy for each parameter across imaging distance differences were evaluated $\Delta d$ (Fig.~\ref{F3}b) and interpreted the results using the ground-truth values in Supplementary Table 1. Optimal differences for $\alpha$ were generally intermediate in all three channels. For $\beta$, its optimal distance difference tends to be large in the red and green channels and short in the blue channel. Blue channel ground-truth values of ${B}^{\infty}$ and ${\beta}^{B}$ were substantially higher than in red and green, with distinct accuracy curves and optima. Across all four water types (Supplementary Table 2), the optimal difference depended on the parameter, its value, the spectral channel, and water conditions. No single difference maximized accuracy for all parameters simultaneously.

To isolate the effect of varying the imaging distance difference, we held observation count constant across three schemes: an optimal single difference, a repeated single difference, and the full combination of differences (Supplementary Table 3).As is shown in Fig.~\ref{F3}c, the full combination achieved approximately 98\% inversion accuracy across three channels and five parameters, compared with approximately 94\% for most results from the two single-difference schemes. This gain supports the value of complementary constraints for joint inversion.

\begin{figure*}[t]
\centering
\includegraphics[width=\textwidth,keepaspectratio]{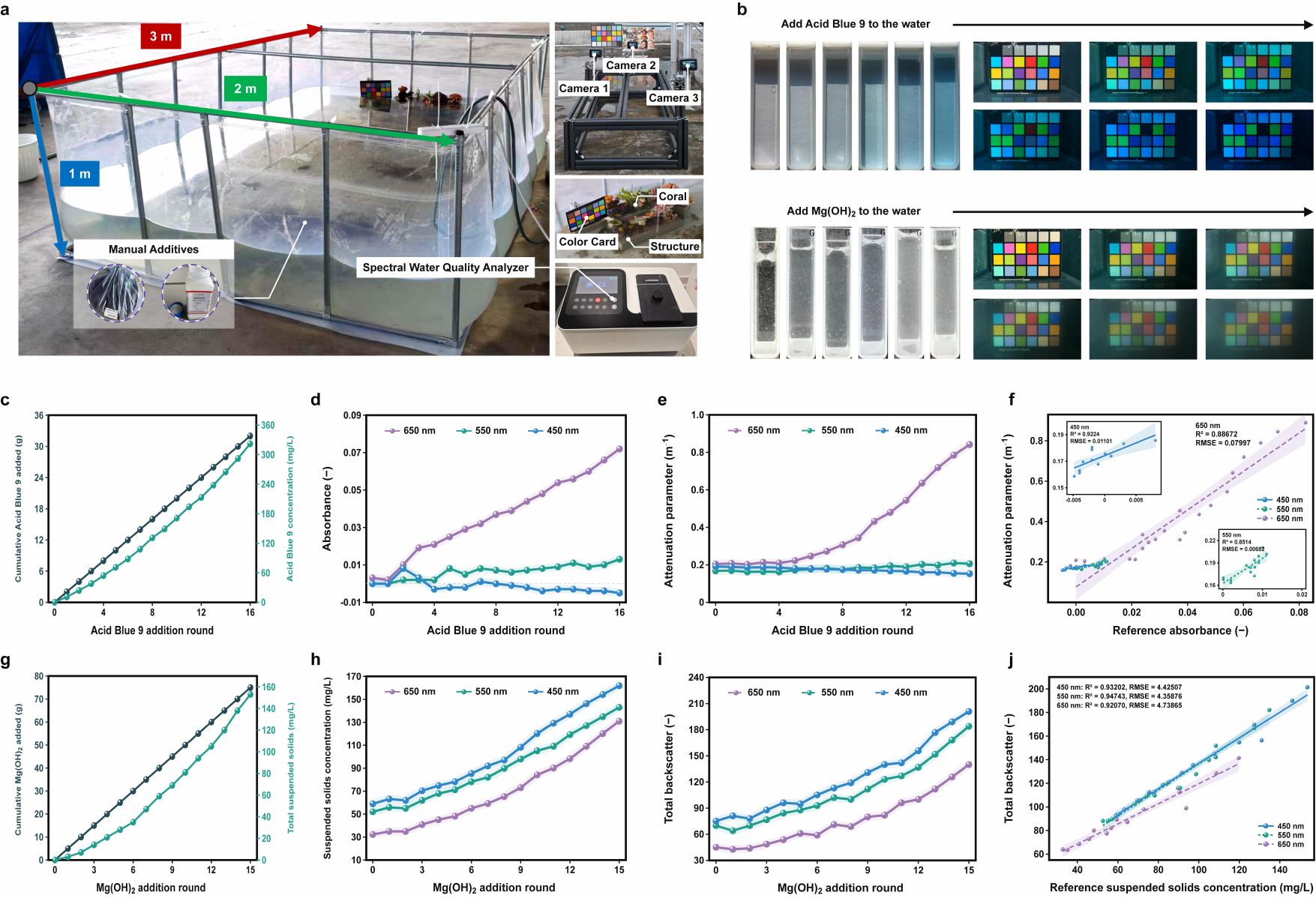}
\caption{\textbf{Experimental setup, data acquisition and analysis for the controlled water tank experiments.} \textbf{a} Water tank setup. \textbf{b} Changes in sampled water following successive additions of substances in the attenuation and scattering experiments.  \textbf{c} Amount of Acid Blue 9 added and its concentration in water over successive additions. \textbf{d} Reference absorbance measured by the spectroscopic instrument. \textbf{e} Attenuation coefficients estimated from differential observations across multiple imaging distances over successive additions. \textbf{f} Calibration relationships between the estimated attenuation coefficients and reference absorbance. \textbf{g} Amount of $\mathrm{Mg(OH)}_{2}$ added and suspended solids concentration over successive additions. \textbf{h} Reference suspended solids concentration measured by the spectroscopic instrument. \textbf{i} Total backscattering estimated from differential observations across multiple imaging distances over successive additions. \textbf{j} Calibration relationships between the estimated total backscattering and reference suspended solids concentration.}
\label{F4}
\end{figure*}

We further grouped imaging distance differences into short (S), intermediate (M), and long (L) ranges and removed ranges individually and in combination (Fig.~\ref{F3}e). Red-channel $\alpha$ and $\beta$ showed larger accuracy losses when S–M or S–L was removed, whereas green-channel $\alpha$ and $G$ were more sensitive to removing M–L. Blue-channel parameters also depended on the distance differences used. The constraints therefore varied across parameters and channels, supporting the use of multiple differences for joint inversion.

The regularization ablation (Fig.\ref{F3}f) shows that, as noise increased from 0\% to 5\%, inversion accuracy fell from approximately 96\% to 90\% without regularization. With regularization, accuracy reached approximately 98\% under noise-free conditions and remained above 95\% at 5\% noise, demonstrating reduced noise sensitivity. Across all four water types, joint inversion using multiple differences in imaging distance outperformed inversion using a single difference by approximately 3 percentage points on average (Fig.\ref{F3}d). This advantage persisted in absorption-dominated Type 3 and scattering-dominated Type 4, supporting the accuracy and robustness of joint inversion across varying water conditions.

The inverted parameters were used for image restoration and compared against ULAP\cite{22}, CBLA\cite{23}, Fusion\cite{24}, LANet\cite{25}, PUIE\cite{26}, CLUIE\cite{27}, HUPE\cite{28}, SSUIE\cite{29}, and CLIP-UIE\cite{30}. Across all four water types, degraded images exhibit color casts, contrast loss, and blurred details (Supplementary Figure 1). Although some comparison methods improve visibility, residual color casts or excessive enhancement cause local colors and tonal relationships to deviate from the references. Our method recovers colors, tonal gradations, and structural details more faithfully, including in the more severely degraded Type 4.

The quantitative results (Table~\ref{T1}), averaged over the images in each group, agreed with the visual findings. Our method achieved the lowest $\Delta E_{00}$ and highest SSIM in all four water types. Compared with the best overall average for each metric among the comparison methods, our method reduced $\Delta E_{00}$ from 9.22 to 4.39 and increased SSIM from 0.854 to 0.909. Even in the more severely degraded Type 4, it outperformed all comparison methods on both metrics with $\Delta E_{00}$ of 4.73 and SSIM of 0.891.

Overall, combining complementary imaging distance differences improved inversion accuracy. With regularization, this approach reduced noise-induced fluctuations in parameter estimates and maintained relatively stable performance across water types. Both visual and quantitative comparisons showed that, under ideal simulation conditions, restoration using the estimated parameters recovered target colors and structures more accurately and generally outperformed the comparison methods. These findings support joint inversion across multiple distance differences and show that accurate estimates can support high-fidelity restoration.

\subsection*{Cross-validation experiment in controlled tank}
Simulations validated inversion from multi-distance differential observations under known conditions. To test whether the estimates characterize image degradation in real water\cite{33}, we varied attenuation and scattering condition in two tank experiments\cite{18,34}. Multiple cameras simultaneously imaged a submerged color chart (Fig.~\ref{F4}a) as we progressively added Acid Blue 9 in one experiment and magnesium hydroxide particles in the other. We compared the estimated attenuation coefficient and total backscatter with reference absorbance $A_{\mathrm{ref}}$ and suspended solids concentration $S_{\mathrm{ref}}$, respectively, measured independently with a spectral water quality analyzer. By examining trends, spectral responses, and correlations to assess how consistently the estimates tracked water conditions.

Successive additions of Acid Blue 9 produced a controlled attenuation gradient (Fig.~\ref{F4}c). As the water changed, the chart changed in color and brightness (Fig.~\ref{F4}b). After each addition, reference absorbance (Fig.~\ref{F4}d) and estimated attenuation coefficients (Fig.~\ref{F4}e) showed similar spectral responses: both increased most at 650 nm, more gradually at 550 nm, and only slightly at 450 nm. Wavelength-specific fits showed an overall positive correlation (Fig.~\ref{F4}f), providing a basis for calibration. Despite differences in measurement principles, physical definitions, and units, the two quantities followed consistent trends across wavelengths. Thus, attenuation coefficients estimated from multi-distance differential observations respond to changes in water absorption.

Successive additions of magnesium hydroxide particles increased turbidity, producing a whitish veil and reducing the contrast of the chart and background structures (Fig.~\ref{F4}b). The relationship between cumulative added mass and suspended solids concentration (Fig.~\ref{F4}g) was not consistently linear, possibly reflecting particle dispersion, aggregation, settling, and changes in size distribution. Despite local fluctuations, reference suspended solids concentration (Fig.~\ref{F4}h) and estimated total backscatter at 450, 550, and 650 nm (Fig.~\ref{F4}i) generally rose with successive additions. All wavelength-specific fits yielded $R^2>0.90$. Correlation was strongest at 450 nm, fitting error was lowest at 550 nm, and response sensitivity was comparatively low at 650 nm (Fig.~\ref{F4}j). Within the experimental range, estimated total backscatter tracked changes in suspended solids concentration, but their relationship requires wavelength-specific calibration.

The estimated attenuation coefficient and total backscatter show a consistent trend of change with reference absorbance and suspended solids concentration. Image restoration across tank conditions (Supplementary Figure 2) further supports inverted parameters as indicators of water conditions. Although they differ in physical definition, dimensions, and measurement geometry, wavelength-specific calibration can relate each estimate to its reference as water conditions change. With calibration across additional water conditions and long-term validation, the method could track water optical properties during underwater imaging and provide complementary information for monitoring suspended solids, detecting water quality anomalies, and sensing underwater environments.

\subsection*{Image restoration and downstream task performance}

\begin{figure*}[htbp]
\centering
\includegraphics[width=\textwidth,keepaspectratio]{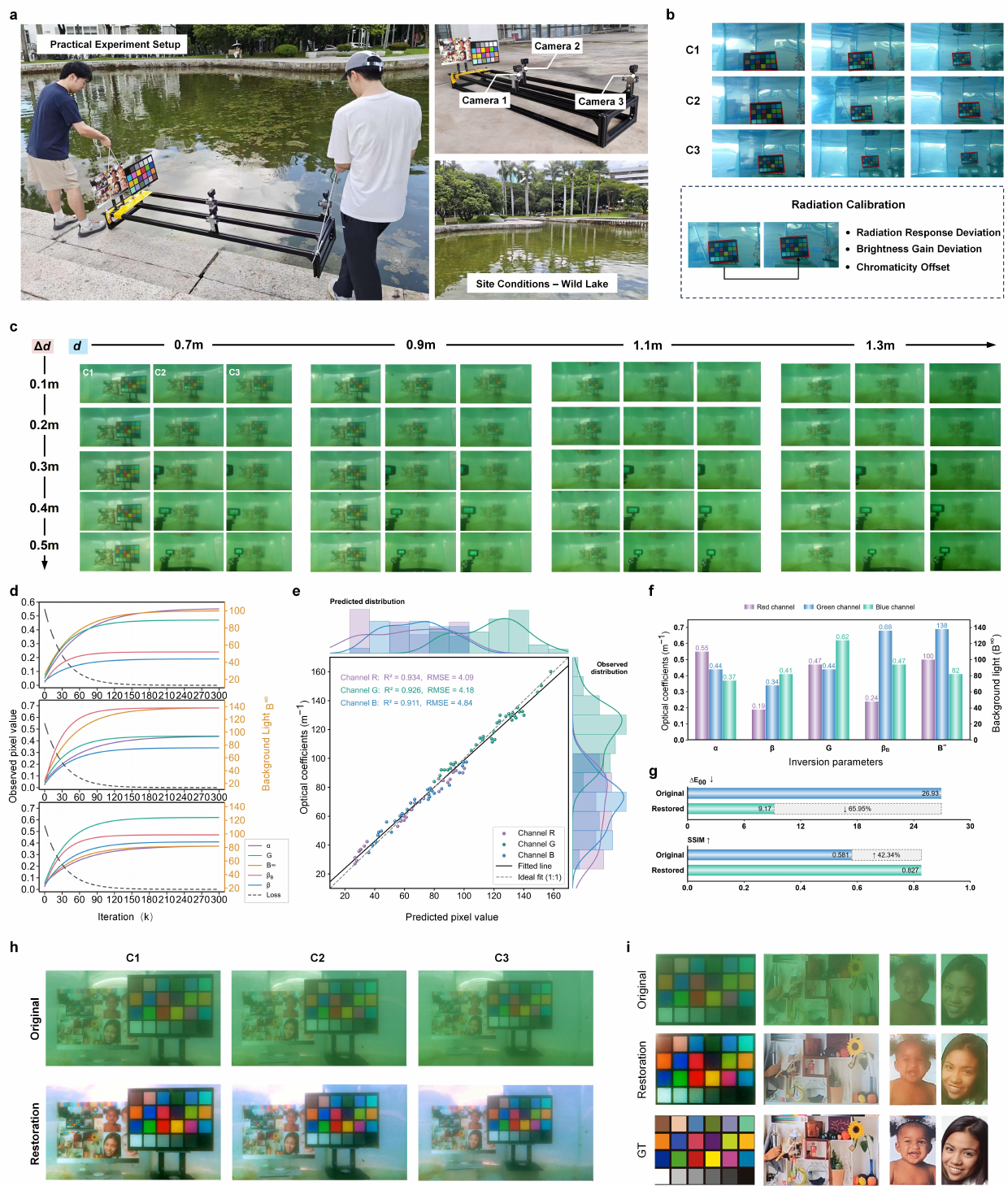}
\caption{\textbf{Measuring water optical parameters based on multi-camera differential observation and image restoration in a natural water body.} \textbf{a} Experimental environment and data acquisition procedure. \textbf{b} Radiometric consistency calibration mapping the outputs of different cameras onto a common response scale. \textbf{c} Image acquisition across multiple imaging distances. \textbf{d} Iterative parameter estimation for the R, G and B channels. \textbf{e} Comparison between predicted and observed images at longer imaging distances. \textbf{f}  Estimated parameter values. \textbf{g} Color difference metric ${\Delta E}_{00}$  and structural similarity (SSIM) before and after restoration. \textbf{h} Overall restoration results. \textbf{i} Enlarged views and ground-truth reference images (GT).}
\label{F5}
\end{figure*}

We evaluated parameter-driven image restoration in an outdoor lake (Fig.~\ref{F5}a). With reference images and geometric ground truth, we compared our method with representative alternatives to assess how reliably the estimated parameters recovered target colors and geometry. Metrics included color difference ${\Delta E}_{00}$, structural similarity (SSIM)\cite{31,32}, feature detection and matching counts, and 3D reconstruction error.

As shown in Fig.~\ref{F5}a, three cameras and target formed a single assembly. After geometric calibration, image matching, and radiometric consistency calibration (Fig.~\ref{F5}b), cameras C1, C2, and C3 acquired images for each of 20 configurations of imaging distance differences (Fig.~\ref{F5}c). With increasing distance, contrast and color saturation decreased, while the green cast and veiling haze intensified

Estimating parameters for the R, G, and B channels from these observations. Loss decreased rapidly in early iterations for all channels, and estimates stabilized after approximately 180 iterations (Fig.~\ref{F5}d). Red light showed the strongest absorption (Fig.~\ref{F5}f). Scattering coefficients followed $\beta\left(B\right)>\beta\left(G\right)>\beta\left(R\right)$, and background brightness followed ${B}^{\infty}\left(G\right)>{B}^{\infty}\left(R\right)>{B}^{\infty}\left(B\right)$. These patterns agree with the observed red-channel attenuation, brighter green background, and stronger haze at longer distances, suggesting that absorption, scattering, and background light jointly produced the green cast. Using the estimated parameters and reference image, we predicted non-reference views that agreed with measurements in all three channels (${R}^{2}>0.8$ and RMSE below 5; Fig.~\ref{F5}e). The estimates thus captured image changes with distance..

After restoration, the mean ${\Delta E}_{00}$ reduced from 26.93 to 9.17 (Fig.~\ref{F5}g) and SSIM increased from 0.593 to 0.843, improving color and structural fidelity. Full images and close-ups showed a weaker green cast and better recovery of color-chart patches, skin tones, and textures in dark regions (Fig.~\ref{F5}h). Restoration recovered major contours and structures even in the more severely degraded C3 images. Residual haze and color casts (Fig.~\ref{F5}h, Fig.~\ref{F5}i) may reflect water heterogeneity, residual camera errors, or image formation model inaccuracies.

\begin{figure*}[htbp]
\centering
\includegraphics[width=\textwidth,keepaspectratio]{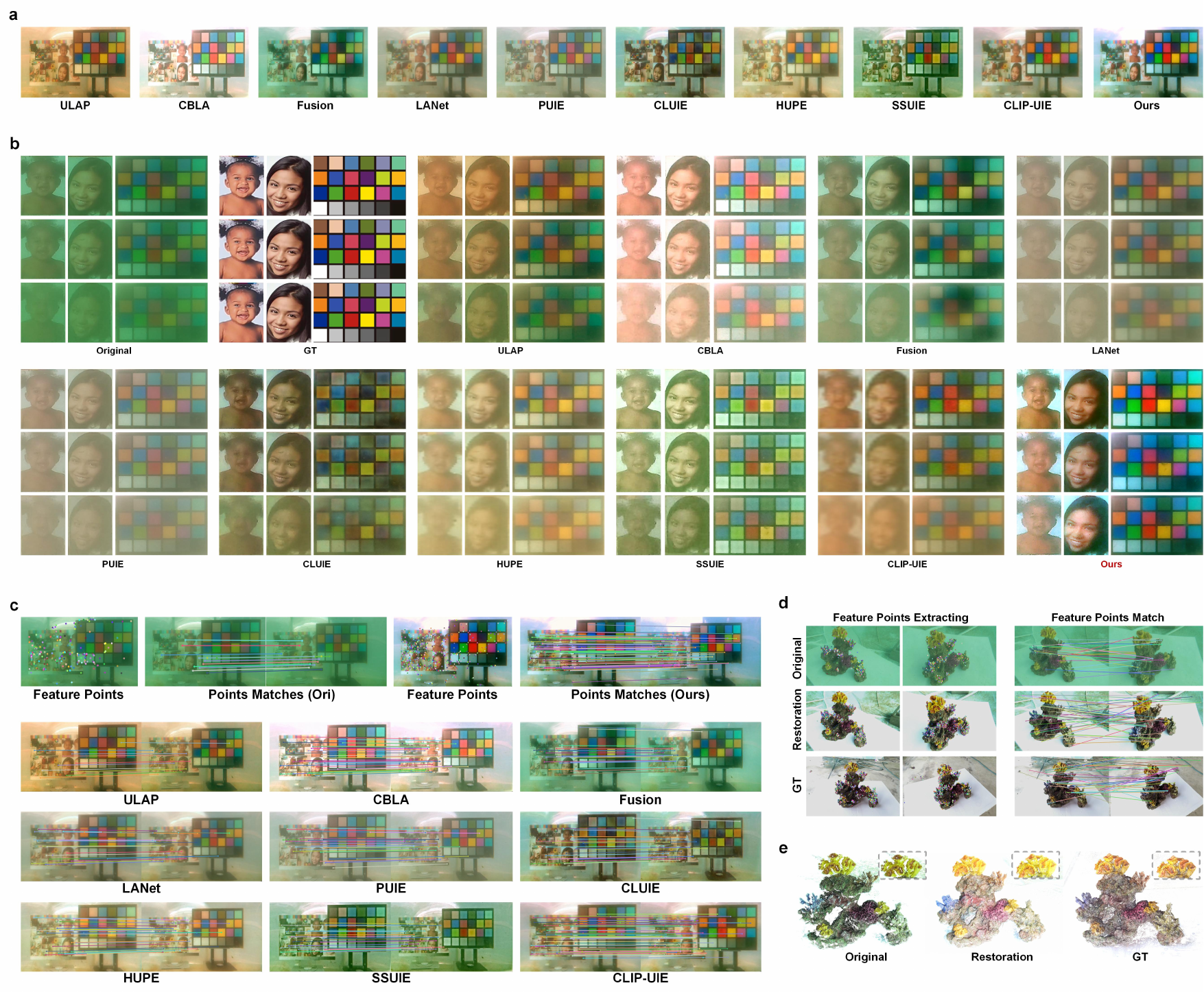}
\caption{\textbf{Comparison of image restoration results in real water.} \textbf{a} Visual comparison of restoration results obtained using ULAP\cite{22}, CBLA\cite{23}, Fusion\cite{24}, LANet\cite{25}, PUIE\cite{26}, CLUIE\cite{27}, HUPE\cite{28}, SSUIE\cite{29}, CLIP-UIE\cite{30} and our method. \textbf{b} Close-up comparisons of restored color charts, portraits, and other details. \textbf{c} Visualization of feature point detection and matching.\textbf{d} Visual comparison of feature extraction and matching from the original underwater images and restored images, using the geometry obtained in air as ground truth (GT). \textbf{e} Visualization of three-dimensional imaging results.}
\label{F6}
\end{figure*}

In real water, Fusion\cite{24} and HUPE\cite{28} left residual color casts, CBLA\cite{23} produced excessive brightness, and SSUIE\cite{29} and CLUIE\cite{27} yielded insufficient saturation (Fig.~\ref{F6}a, Fig.~\ref{F6}b). Our method reproduced color-chart patches, skin tones, and local textures more faithfully relative to the reference images. It achieved the lowest mean ${\Delta E}_{00}$, approximately 29\% below the next-best value of 12.89 from CLIP-UIE\cite{30} (Table~\ref{T2}). Mean SSIM reached 0.843, exceeding the next-best value of 0.793 by 0.05. These results show that the inverted parameters supported color correction while preserving structure.

Compared with simulations, all methods showed larger color differences in real water, most had lower SSIM, and their rankings varied (Table~\ref{T1} and Table~\ref{T2}). Fusion had relatively low color differences in simulations but larger differences than HUPE\cite{28}, LANet\cite{25}, and PUIE\cite{26} in real water, where CLIP-UIE\cite{30} showed comparatively strong color recovery. Our method achieved the lowest color difference and highest SSIM in both settings, although fidelity declined in real water. Accurate estimates supported high-fidelity restoration under ideal conditions. Noise, calibration errors, water heterogeneity, and model mismatch may affect real-world restoration. Further researching their effects on reconstruction errors could clarify the method’s applicability and performance limits.

Our method detected an average of 2,138 feature points and obtained 589 matches (Fig.~\ref{F6}c, Table~\ref{T2}). These counts exceeded the next-best detection count from CLIP-UIE\cite{30} by 16.4\% and the next-best matching count from CBLA\cite{23} by 56.6\%. More detections did not always yield more matches: CLUIE\cite{27} and SSUIE\cite{29} detected more features on average than CBLA\cite{23} but produced fewer matches (Fig.~\ref{F6}c). Gains in both detectable features and cross-view matches of our method support parameter-driven restoration for downstream visual tasks.

Restored images improved 3D recovery of target geometry (Fig.~\ref{F6}d, Fig.~\ref{F6}e). With the coral reef model reconstructed in air as the reference, restoration reduced reconstruction RMSE\cite{35} from 3.48 cm to 1.56 cm (approximately 55\%) and increased the F-score\cite{36} from 56.8\% to 78.6\%. Our method achieved the lowest RMSE among the methods evaluated in real water (Table~\ref{T2}). Compared with the next-best method, CLIP-UIE\cite{30}, RMSE was 0.22 cm lower (approximately 12.4\%) and the F-score was 4.4 percentage points higher. Under the tested conditions, more matches and lower reconstruction error indicated better cross-view correspondence and more accurate recovery of target geometry for quantitative measurement.

Across the tested real-water conditions and scenes, parameter-driven restoration achieved higher color and structural fidelity than the comparison methods. Restored images yielded more detectable local features and cross-view matches and reduced 3D reconstruction error. These gains in appearance and geometric accuracy demonstrate the value of the estimated parameters for restoration and downstream visual tasks.

\begin{table*}[htbp]
\centering
\refstepcounter{table}
\label{T2}
\textbf{Tab.~\thetable\ Quantitative evaluation of image restoration,
feature description, and 3D reconstruction in real-world underwater scenes}
\par\medskip

\scriptsize\bfseries
\renewcommand{\arraystretch}{1.5}
\resizebox{\textwidth}{!}{%
\begin{tabular}{ll*{11}{c}}
\toprule
\multirow{2}{*}{Category}
  & \multirow{2}{*}{Metric}
  & \multicolumn{11}{c}{Method} \\
\cmidrule(lr){3-13}
  & & Ori & ULAP\cite{22} & CBLA\cite{23} & Fusion\cite{24}
    & LANet\cite{25} & PUIE\cite{26} & CLUIE\cite{27}
    & HUPE\cite{28} & SSUIE\cite{29} & CLIP-UIE\cite{30} & Ours \\
\midrule

\multirow{2}{*}{\shortstack[l]{Image restoration\\(mean)}}
  & $\Delta E_{00}\downarrow$
  & 26.93 & 22.87 & 13.86 & 16.28 & 15.77 & 14.68
  & 16.24 & 13.76 & 15.63 & 12.89 & 9.17 \\
  & $\mathrm{SSIM}\uparrow$
  & 0.593 & 0.723 & 0.746 & 0.762 & 0.779 & 0.767
  & 0.742 & 0.764 & 0.786 & 0.793 & 0.843 \\
\midrule

\multirow{2}{*}{\shortstack[l]{Feature description\\(mean)}}
  & Feature points
  & 527 & 1139 & 1451 & 1487 & 1368 & 1424
  & 1737 & 1478 & 1692 & 1836 & 2138 \\
  & Matches
  & 87 & 226 & 376 & 337 & 343 & 351
  & 344 & 332 & 326 & 362 & 589 \\
\midrule

\multirow{2}{*}{3D reconstruction}
  & RMSE$\downarrow$ (cm)
  & 3.48 & 2.31 & 2.11 & 2.26 & 2.09 & 1.93
  & 2.05 & 1.84 & 1.91 & 1.78 & 1.56 \\
  & F-score$\uparrow$ (\%)
  & 56.8 & 61.4 & 64.1 & 63.4 & 67.3 & 69.6
  & 68.2 & 71.3 & 70.4 & 74.2 & 78.6 \\
\bottomrule
\end{tabular}%
}
\end{table*}

\section*{Discussion}

This study presents a framework for measuring water optical parameters through synchronous multi-camera differential observations. By establishing relative degradation relationships across different imaging distances, the framework exploits the distinct responses of absorption, forward scattering and backscattering over different propagation scales to construct complementary observational constraints and improve parameter identifiability. Simulations, experiments in controlled tanks and natural waters validated the framework’s effectiveness in parameter inversion, characterization of water optical properties, and image restoration for downstream vision tasks.

Expanding spectral coverage, optimizing combinations of propagation distance differences, and refining spectral radiometric calibration could extend the framework to underwater multi spectral imaging for tracking changes in suspended matter and detecting water quality anomalies. Its approach that identifies the optical behavior of media based on differences in imaging distance is also expected to be extended to imaging scenarios such as rain and fog, providing a reference for the development of a calibratable and verifiable optical measurement system for media.

The experiments also revealed limitations of the framework in practice. Under ideal simulation conditions, image formation follows the inversion model, and both propagation distance and noise are controlled, enabling accurate parameter estimation and high-fidelity image restoration. In real water, restoration fidelity declined, although the method retained an advantage over the alternatives evaluated. Imaging noise, errors in imaging distance calibration, radiometric calibration errors, variable natural illumination, and water heterogeneity may contribute to this decline\cite{37,38}. These findings suggest that identifiability does not necessarily guarantee the accurate estimates of optical parameters\cite{48}.

Even accurate estimates of water optical parameters cannot guarantee trustworthy image restoration or reliable downstream vision tasks. Errors may propagate and information may be lost at each stage, from parameter estimation through image restoration to task execution. Future research should therefore determine which parameters are identifiable, how accurately they can be estimated, which target information can be reliably recovered, and whether it meets practical task requirements. Addressing these questions would help build a quantitative underwater optical sensing framework linking parameter identifiability, the trustworthiness of restored images, and their usability for downstream tasks\cite{39,54}.

\section*{Methods}
\subsection*{Imaging system and acquisition protocol}
Three GoPro HERO9 Black cameras with parallel optical axes acquired synchronized images at different imaging distances, configured by adjusting their positions relative to the target. The maximum software synchronization error was 2ms.

Exposure, white balance and internal image-processing settings were fixed, with automatic exposure and white balance disabled. Images were saved as 1920 × 1080-pixel, 24-bit PNG files without additional display enhancement. Checkerboard-based geometric calibration yielded an error of 0.23 pixels, and feature matching established correspondences within overlapping fields of view\cite{41}. The water was allowed to settle for 60s between configurations to reduce particle disturbances.

Before data acquisition, radiometric consistency calibration was performed to ensure consistent brightness and color responses across cameras imaging the same target under identical illumination, as follows:

\begin{equation}
{I}_{i,c}^{cal}={a}_{i,c}\left({I}_{i,c}^{raw}-{D}_{i,c}\right)+{b}_{i,c}
\tag{22}
\end{equation}
Here, ${I}_{i,c}^{raw}$, ${D}_{i,c}$, and ${I}_{i,c}^{cal}$ denote the raw, dark-field, and calibrated image responses, respectively, while ${a}_{i,c}$ and ${b}_{i,c}$ are the radiometric calibration coefficients relative to the reference camera\cite{42,43}.

\subsection*{Experiments setup}
Simulated images with the Jaffe–McGlamery model using undegraded Blender renderings at multiple distances and RGB water optical parameters from Supplementary Table 1. Distance differences ranged from 0 to 6 m in 0.1 m increments relative to a 0.5 m reference. Brightness differences between reference and non-reference images yielded parameter estimates. We defined inversion accuracy as
\begin{equation}
\mathrm{precision}=1-\frac{\left\lVert\theta_i-\hat{\theta}_i\right\rVert}{\theta_i}
\tag{23}
\end{equation}

where $\theta_i$ and $\hat{\theta}_i$ denote ground-truth and estimated values, respectively. All other model settings, constraints, initialization, optimization and stopping criteria remained fixed. We added Gaussian noise at levels relative to the degraded images.

In separate cross-validation experiments, we fully dissolved Acid Blue 9 to vary water spectral attenuation and added sparingly soluble $\mathrm{Mg(OH)}_{2}$ to form white suspended particles and vary suspended solids concentration. An MDS-E63 spectral water quality analyzer provided independent reference measurements of absorbance and suspended solids concentration. We calculated absorbance as:
\begin{equation}
A(\lambda)=-\log_{10}\!\left[\frac{I(\lambda)-I_{\mathrm{dark}}(\lambda)}{I_0(\lambda)-I_{\mathrm{dark}}(\lambda)}\right]
\tag{24}
\end{equation}

where $A(\lambda)$ is dimensionless and $I_0(\lambda)$, $I(\lambda)$, and $I_{\mathrm{dark}}(\lambda)$ denote the reference light signal, light signal transmitted through the sample, and dark-current response, respectively. We calculated suspended solids concentration as
\begin{equation}
C_{\mathrm{TSS,ref}}=kS+b
\tag{25}
\end{equation}
where $S$ is the instrument’s scattering response and $k=3738$ and $b=-10.87$ are its calibration coefficients.

Quantitative evaluation experiments were evaluated in Shenzhen University’s artificial lake on 5 July 2026. With the cameras and target submerged to 70 cm, we acquired synchronized images from C1, C2 and C3 for each of 20 distance-difference configurations (Supplementary Table 4). We captured reference images in air under natural light and aligned them using fixed targets.

Color fidelity was assessed by mean color-chart $\Delta E_{00}$ relative to the in-air reference and structural consistency by SSIM. We extracted and matched SIFT\cite{44} features with identical thresholds and recorded mean match counts. COLMAP\cite{45,46} reconstructed 3D geometry from original and restored images with identical settings. To align underwater geometry with the in-air reference, we estimated rotation, translation and uniform scale from corresponding 3D points on fixed targets using the Umeyama method\cite{47}. Geometric metrics were point-to-point RMSE and the F-score at a 1 cm threshold. Both image sets underwent identical processing and evaluation over the same regions.




\section*{Data availability}
The data that support the findings of this study are available from the corresponding author upon reasonable request.
\section*{Code availability}
The custom code used to estimate the optical parameters is available
from the corresponding author to editors and reviewers upon request
during peer review. The version used in this study will be made
publicly available upon publication.

\bibliography{sn-bibliography}%

\section*{Acknowledgements}
This work was supported by the Disciplines Breakthrough Project in Aerospace Information and Spatiotemporal Intelligence, MOE, China; the Shenzhen Science and Technology Program (KQTD20200909113951005); and the Research Team Cultivation Program of Shenzhen University (2023JCT003).

\section*{Author contributions}
D.J.Z. contributed to the conceptualization of the methodology and study design, acquired funding, supervised the project, and revised the manuscript. Y.F.Z. designed the methodology, conducted the experiments, collected and analyzed the experimental data, implemented the algorithms, validated the results, and drafted and revised the manuscript. H.C.M. conceived the study, designed the methodology, conducted the experiments, analyzed and validated the experimental results, and revised the manuscript. Q.Q.L. contributed to the conceptualization of the methodology and revised the manuscript. J.Y.Z. curated the data and analyzed and validated the results. 

\section*{Competing Interests}
The authors declare that they have no competing interests.
\section*{Additional information}
Supplementary information 
\end{document}